\documentclass[10pt,journal,compsoc]{IEEEtran}
\IEEEoverridecommandlockouts

\usepackage[T1]{fontenc}
\usepackage{amsmath,amssymb}
\usepackage{graphicx}
\usepackage{booktabs}
\usepackage{cite}
\usepackage{flushend}
\usepackage{microtype}
\usepackage[hidelinks,bookmarksnumbered]{hyperref}

\hypersetup{pdftitle={Who Decides the Next Move? Phase-Aware Decision Allocation for Efficient Robot-Use Agents}}
\DeclareMathOperator{\softplus}{softplus}
\DeclareMathOperator{\diag}{diag}
\newcommand{\xy}{\mathrm{xy}}
\newcommand{\panelref}[2]{Fig.~\ref{#1}(#2)}
\newcommand{\figref}[1]{Fig.~\ref{#1}}
\newcommand{\unit}[2]{\ensuremath{#1\,\mathrm{#2}}}
\newcommand{\degval}[1]{\ensuremath{#1^{\circ}}}
\begin{document}

\title{Who Decides the Next Move? Phase-Aware Decision Allocation for Robot-Use Agents}
\author{Jinghong~Xu,
	Shengdong~Du\textsuperscript{*},
	Xiuwen~Yi,
	Jie~Hu,
	Yan~Yang,
	Tianrui~Li
	\IEEEcompsocitemizethanks{%
		\IEEEcompsocthanksitem J. Xu, S. Du, X. Yi, J. Hu, Y. Yang, and T. Li are with the School of Computing and Artificial Intelligence, Southwest Jiaotong University, Chengdu 611756, China.
		\IEEEcompsocthanksitem J. Xu, S. Du, X. Yi, J. Hu, Y. Yang, and T. Li are also with the Engineering Research Center of Sustainable Urban Intelligent Transportation, Ministry of Education, Chengdu 611756, China. E-mail: xjh@my.swjtu.edu.cn, \{sddu,xiuwenyi,jiehu,yyang,trli\}@swjtu.edu.cn.}%
	\thanks{\textsuperscript{*}Corresponding author:
		Shengdong Du (e-mail: sddu@swjtu.edu.cn).}}

\IEEEtitleabstractindextext{%
\begin{abstract}
Robot-use agents often consult a vision-language model (VLM) for successive motion adjustments even when local feedback suffices.  We observe that the need for semantic reasoning varies across action phases, while similar geometric decisions recur across tasks. We introduce PhaseRUA, a phase-aware decision allocation framework that determines when the VLM should intervene and what it needs to decide. The VLM generates an action phase plan online from the instruction and scene observations. Phase objectives and tool constraints focus its reasoning on the current operation. PhaseRUA delegates motion corrections to local controllers and returns control to the VLM at critical decisions, such as whether to release an object. We further decouple task interpretation from local manipulation by learning reusable language-free manipulation skills. Once the VLM selects a target region, each skill can make successive geometric decisions in a single invocation using visual and proprioceptive feedback. We train both skills exclusively on randomized synthetic scenes generated independently of the evaluation tasks. No component of PhaseRUA requires downstream training or fine-tuning. Experimental results demonstrate that PhaseRUA reduces both the frequency of VLM invocations and the reasoning overhead per invocation, substantially improving execution efficiency while maintaining a high task success rate.
\end{abstract}

}
\maketitle
\section{Introduction}
\label{sec:intro}

Vision-language-action models (VLAs) such as RT-2 and OpenVLA jointly learn to map visual observations and language instructions to robot actions~\cite{rt2,openvla}. They bring the semantic understanding of pretrained models into robot control and predict actions end to end from multimodal inputs. However, these approaches typically rely on large collections of robot manipulation data. Adapting them to new tasks often requires additional data collection and fine-tuning. Advances in task planning and tool use by vision-language models (VLMs) have opened up another approach to general-purpose manipulation through robot-use agents (RUAs)~\cite{via,showharness}. In this paradigm, the VLM interacts with the environment over multiple rounds by calling tools for perception, spatial measurement and motion control. It decides what to do next based on current observations and execution feedback. By decoupling high-level task reasoning from low-level motion control, RUAs can draw on the knowledge and reasoning capabilities of general-purpose VLMs, reduce their dependence on large-scale robot demonstrations and acquire new capabilities by extending the tool set. With suitable tool interfaces, RUAs can even transfer zero-shot across tasks, scenes and robot embodiments without any additional fine-tuning of the VLM~\cite{via,showharness,k1}. For example, Robo-Harness K1~\cite{k1} exposes region localization, depth measurement, visual tracking and grasp geometry estimation as callable tools. The same general-purpose VLM can then perform tasks ranging from tabletop rearrangement to bimanual and mobile manipulation across robot platforms.

\begin{figure*}[!t]
  \centering
  \includegraphics[width=\textwidth]{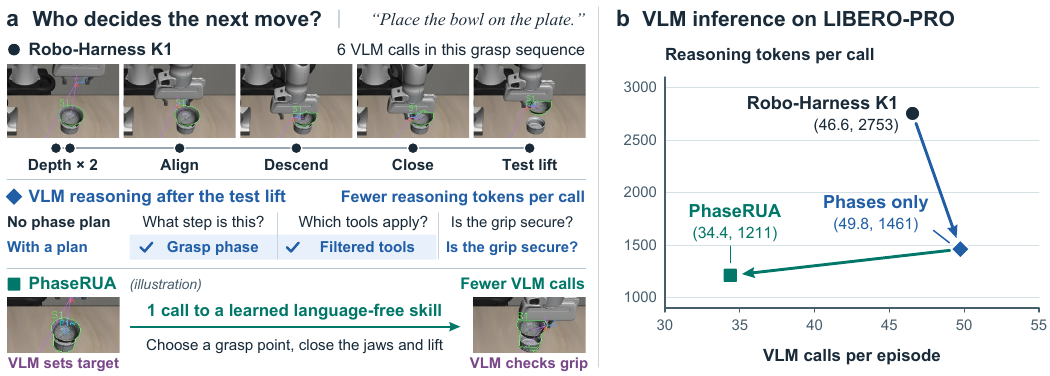}
  \caption{Who decides the next move? (a) A recorded K1 grasp and an illustration of phase-aware reasoning and skill delegation. The questions illustrate the scope of a decision after a test lift. (b) VLM calls per episode and reasoning tokens per call on LIBERO-PRO.}
  \label{fig:motivation}
\end{figure*}

The flexibility and extensibility of RUAs come with substantial execution latency because they rely on frequent vision-language inference. In a typical RUA, the VLM repeatedly processes visual observations, analyzes execution feedback, selects tools and generates their arguments. Completing a single task often entails many rounds of inference. Robo-Harness K1~\cite{k1} reports that model requests account for 77\% and 83\% of total episode time in its Gemini and Astra evaluations on LIBERO-PRO, respectively. Recent work has reduced per-round latency through post-training~\cite{fastrua} or used speculative execution to overlap model inference with robot actions~\cite{specrua}. We examine how decision-making responsibilities are allocated during manipulation. Without explicit action phases, the VLM may repeatedly need to reconstruct task progress from the interaction history and current observation, identify the immediate goal and choose the appropriate tools. Even after the goal is clear, the robot often needs to make a series of motion adjustments in response to feedback. In the grasp sequence at the top of \panelref{fig:motivation}{a}, Robo-Harness K1 calls the VLM six times for depth measurements, gripper alignment, descent, closure and a test lift. If every adjustment depends on the VLM, frequent calls and repeated reasoning across rounds further increase execution costs. \emph{Does the VLM need to participate in every motion decision during manipulation? When its involvement is necessary, how much of the task does it need to reconsider?}

We observe that the decisions required within a task vary substantially across action phases, while similar phases in different tasks often share local decision processes. Consider the task of placing a bowl into a basket. During the transport phase, once the target waypoint is determined, the motion controller can autonomously adjust the gripper’s motion based on position feedback. During the placement phase, however, if the gripper grasps the bowl by its rim, the bowl’s body, offset from the gripper’s center, may still collide with the rim of the basket even when the gripper precisely reaches the designated waypoint. The robot must adjust the placement pose based on the geometry of the held object, its offset from the gripper and the space available in the target region. Placing a milk carton in a basket involves similar geometric decisions. Once the VLM has identified the object and target region, these decisions can be made from visual observations and proprioceptive feedback alone, without the original instruction. As illustrated at the bottom of \panelref{fig:motivation}{a}, a single invocation of a reusable language-free manipulation skill can consolidate grasp decisions that would otherwise require several rounds of VLM interaction. The VLM need only specify the target before execution and inspect the latest observation afterward to determine whether the grasp is secure. Yet if descent stops early, the bowl may have reached the bottom of the basket or caught on the rim. The agent still needs a fresh observation to decide whether to release it. This raises a central question. \emph{How can an agent allocate decisions among a VLM, motion controllers and language-free skills according to the demands of each action phase, reducing vision-language inference costs while retaining the ability to handle complex interactions and unexpected events?}

We propose PhaseRUA, a phase-aware decision allocation framework for Robot-Use Agents. \textbf{The key idea is to use action phase objectives and execution feedback to determine when the VLM should intervene and what it needs to decide, while delegating recurring sequences of local decisions to motion controllers and reusable language-free manipulation skills.} Specifically, PhaseRUA leverages the task understanding and planning capabilities of the VLM to generate an action phase plan from scene observations, with explicit phase objectives and phase handoff conditions. During execution, this plan enables the VLM to focus on the decision-making requirements of the current phase, reducing the need to repeatedly reassess task progress and the current phase objective across interaction rounds. PhaseRUA delegates decisions that motion feedback alone can resolve to a local motion controller for autonomous execution and bounded residual correction. We further decouple task interpretation from local skill learning by exploiting the geometric decisions common to similar phases across tasks. This yields \emph{Reusable Language-Free Manipulation Skills}. Once the VLM interprets the task and specifies the target, language-free skills can focus on achieving that goal using visual geometry and robot state. These skills consolidate local geometric decisions and motion adjustments that would otherwise require multiple rounds of VLM involvement into a single skill invocation, thereby reducing the number of VLM calls during manipulation. Trained on synthetic data generated through scene randomization independently of the downstream evaluation tasks, these skills require neither language input nor additional task-specific training. Execution feedback returns control to the VLM at critical interactions or when exceptions arise. On LIBERO-PRO~\cite{libero}, we use the same VLM and reasoning effort and pair episodes by task and initial state.
In this work, our contributions are as follows:
\begin{itemize}
  \item We propose PhaseRUA, a phase-aware decision allocation framework for robot-use agents that requires no task-specific training or fine-tuning on downstream tasks. PhaseRUA organizes online action phase plans into execution intervals and dynamically constrains tool access according to interval objectives and execution states, determining when the VLM should intervene and what it needs to decide.
  \item We develop learned, reusable language-free manipulation skills that decouple task interpretation from local geometric decision-making. Trained exclusively on randomized synthetic scenes generated independently of downstream tasks, these skills can be invoked across tasks to perform multiple local decisions within a single call, returning control to the VLM at critical phase handoffs.
  \item We characterize how decision allocation affects both VLM invocation frequency and reasoning overhead per invocation. Through paired evaluations and ablation studies on LIBERO-PRO, we show that explicit phase objectives and tool constraints can reduce reasoning tokens per call even when the number of calls increases, while reusable language-free skills further reduce both measures.
\end{itemize}
\section{Related Work}
\label{sec:related}

\textbf{Robot-use agents.} Language-guided manipulation systems differ in how they translate task instructions into motion. Vision-language-action (VLA) models such as RT-2~\cite{rt2} and OpenVLA~\cite{openvla} predict actions directly from images and instructions. Hi Robot~\cite{hiRobot} introduces hierarchical control through language-conditioned policies. Robot-use agents (RUAs) enable VLMs to interact with the environment through perception and action tools. VIA~\cite{via} provides a visual control interface, Show-Harness~\cite{showharness} introduces discrete semantic commands, and Robo-Harness K1~\cite{k1} extends perceptual capabilities with spatial measurement, tracking, and grasp estimation tools. Building on K1, we investigate how VLM responsibilities should vary across action phases. To improve RUA efficiency, Fast-RUA~\cite{fastrua} combines 3D perception tools with concise reasoning post-training, while SpecRUA~\cite{specrua} overlaps speculative tool queries with model inference and robot execution. FlashRUA~\cite{flashrua} reduces planner invocations through interruptible action queues, and Robo-Pi~\cite{robopi} enables local feedback control between model calls.

\textbf{Decision allocation across phases.} Task decomposition can guide both motion planning and the choice of executor. ReKep~\cite{rekep} specifies geometric subgoals and path constraints for each stage. Building on Harness VLA, ChunkAct~\cite{chunkact} compiles procedural memory offline into executable action chunks to reduce calls to the LLM planner in VLA-based manipulation. AtomHarness~\cite{atomharness} assigns atomic actions to analytic primitives or a frozen VLA, reserving the LLM for task planning and failure recovery. PhaseRUA keeps the VLM in the control loop without relying on a VLA. The current interval objective and execution state constrain which tools the VLM can invoke. For example, the VLM can delegate placement to a learned language-free skill and use the resulting feedback to decide whether to release the object.

\textbf{Reusable manipulation skills.} Skill reuse depends in part on how a planner specifies what each skill should do. SayCan~\cite{saycan} uses estimates of skill feasibility to guide language-based planning. Skill4Harness~\cite{skill4harness} trains specialized VLA policies on annotated demonstration segments and invokes them with language commands. For grasping and placement, a visual target can often convey the task information needed for local execution. M2T2~\cite{m2t2}  introduces a unified transformer architecture for predicting object-centric grasp and placement poses in cluttered scenes. AnyPlace~\cite{anyplace} pairs VLM-based region selection with a placement model trained on synthetic data. In PhaseRUA, once the VLM selects an object or destination, the skills use visual observations and robot state to predict a grasp point or rank placement poses without language input. We train both models on randomized synthetic scenes generated independently of the evaluation tasks and reuse them across tasks without fine-tuning.
\section{Method}
\label{sec:method}
\begin{figure*}[!t]
	\centering
	\includegraphics[width=\textwidth]{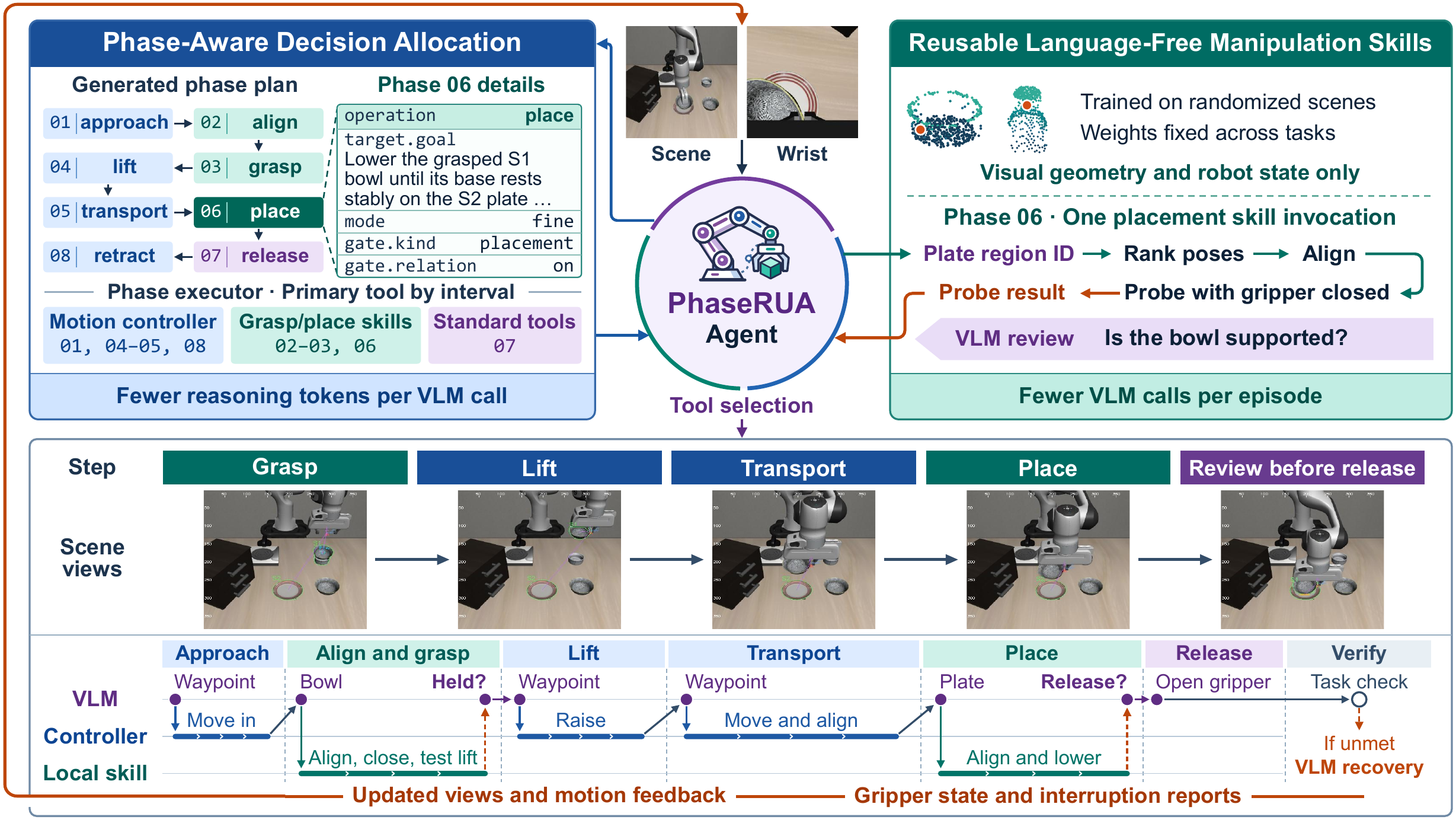}
	\caption{Overview of PhaseRUA. The agent selects tools according
		to the current execution interval and updates its decisions
		based on execution feedback. Phase-aware decision allocation
		narrows the scope of VLM reasoning, while reusable language-free
		manipulation skills consolidate multiple local decisions into
		a single invocation. Colors indicate the primary tool for each
		execution interval. The phase plan and scene views are drawn
		from recorded episodes, while the tool assignments illustrate
		PhaseRUA's execution policy.}
	\label{fig:overview}
\end{figure*}

As illustrated in \figref{fig:overview}, PhaseRUA is a closed-loop robot-use agent that combines two complementary mechanisms. Phase-aware decision allocation organizes manipulation into action phases and translates their objectives and handoff conditions into constraints on tool selection and local execution. By making the current decision objective explicit, it reduces the need for repeated reasoning across interaction rounds. Reusable language-free manipulation skills decouple task interpretation from local geometric decision-making, allowing multiple motion decisions to be completed within a single skill invocation. Execution feedback enables the VLM to verify critical outcomes and intervene when necessary. Together, these mechanisms target both the reasoning overhead per VLM call and the number of calls per episode.

\subsection{From Action Phase Plans to Execution Intervals}
\label{sec:intervals}

\textbf{Observation before planning.} Given an instruction $g$, the VLM combines scene and wrist images with perception tool outputs to record the objects identified so far, their region IDs and any unresolved references. It then generates the phase plan as an ordered sequence of $N$ action phases
\begin{equation}
	\label{eq:plan}
	\begin{aligned}
		\Pi &= (\phi_1,\ldots,\phi_N),\\
		\phi_i &= (o_i,\tau_i,m_i,\kappa_i), \qquad \tau_i=(g_i,R_i),
	\end{aligned}
\end{equation}
where $o_i$ denotes the operation type and $\tau_i$ contains the phase objective $g_i$ and descriptions $R_i$ of roles such as the object and destination. The execution mode $m_i$ distinguishes coarse motions from fine-grained operations. The phase handoff condition $\kappa_i$ specifies what evidence to verify when advancing to the next phase, such as transport error along a designated axis or whether the object follows the gripper during a test lift.

The VLM proposes the task decomposition and phase order. The executor assigns an execution mode to each operation type. It treats approach and retraction as coarse motions, lifting and transport as coarse motions with grasp monitoring, and the remaining actions as fine-grained operations.

\textbf{Tool allocation by interval objective.} Requiring explicit confirmation of every phase objective would introduce extra inference between adjacent actions. We group consecutive fine-grained operations into execution intervals. The objective of the final action phase in each interval serves as the interval objective. A placement or manipulation phase (\texttt{place} or \texttt{manipulate}) ends the current interval. Release phases and coarse motions each form a separate interval. For example, alignment can proceed directly to grasping, while the VLM retains an opportunity to assess the placement before release.

In \figref{fig:overview}, alignment (phase 02) and grasping (phase 03) form a single execution interval whose objective is to establish a secure grasp. The grasp skill can therefore perform alignment, gripper closure, and a test lift in one invocation. In contrast, placement (phase 06) and release (phase 07) remain separate execution intervals. Although both are fine-grained operations, the decision to release the object depends on evidence obtained during placement.

\textbf{Tool selection.} Let $k$ index VLM decision rounds, $t_k$ denote the control step at the start of round $k$, and $i$ index the final action phase of the current execution interval. The executor determines the available tool set $U_k$ from the phase and execution state $s_k$. The state $s_k$ records whether an object is held, which skills have been attempted and the remaining motion budget. Given the current observation $x_k$ and interaction history $h_k$, the VLM selects a tool $u_k$ from this set and its arguments $a_k$.
\begin{equation}
	\label{eq:selection}
	\begin{aligned}
		U_k &= \Gamma(\phi_i,s_k),\\
		(u_k,a_k)&\sim\pi_{\mathrm{VLM}}(\cdot\mid g,x_k,h_k,\phi_i,U_k).
	\end{aligned}
\end{equation}

In~\eqref{eq:selection}, $\Gamma$ restricts the tool set using deterministic rules. During coarse motion, the VLM can query perception tools and specify the primary motion target. The controller initiates residual correction. For eligible execution intervals ending in a grasp or placement phase, the executor first makes perception tools and the corresponding skill available. Once the skill returns control, the VLM can make incremental adjustments with standard tools. In intervals ending in a manipulation phase (\texttt{manipulate}), the VLM can use standard tools from the outset and choose each subsequent action based on contact feedback.

If the robot executes $n_k$ control steps in the current round, then $t_{k+1}=t_k+n_k$. Perception queries leave the robot state unchanged. A single skill invocation can encompass multiple motions and feedback updates.

\subsection{Bounded Execution with Motion Feedback}
\label{sec:motion}

\textbf{Waypoint selection.} The VLM can specify an approach direction so the gripper aligns with a handle before translating. When the object to grasp is unambiguous, the executor can estimate the grasp point and adjust the horizontal coordinates of the approach waypoint for the offset between the finger-pad midpoint and the tool center point (TCP), preserving the original height. The VLM specifies the transport waypoint. If the gripper occludes a previously localized destination before the first lateral motion, the VLM can request one short sideways shift when space permits and select the waypoint from the new image. If clearance is insufficient, the controller can perform one preliminary lift on request while keeping the horizontal target fixed.

\textbf{Bounded residual correction.} Each coarse-motion phase allows one primary motion, during which K1 tracks waypoint $w_i$. Let $p_t$ denote the measured TCP position at step $t$ and $P_i$ a coordinate projection matrix. Approach, lift and retraction retain all three axes. Transport retains the horizontal plane or a single axis specified by the phase plan. After the primary motion, we compute the maximum position error over the last $M$ steps
\begin{equation}
	\label{eq:error}
	e_i=\max_{0\leq j<M}\,\bigl\lVert P_i(w_i-p_{t-j})\bigr\rVert_2 .
\end{equation}

The position criterion is met if all $M$ samples are available and $e_i$ does not exceed the phase tolerance. By default, $M=1$ and the tolerance is \unit{20}{mm}. If the criterion is not met, the controller may correct the translation along the designated axes, limiting the displacement to $\pm 30\,\mathrm{mm}$ per axis. If the primary motion stalls and the orientation error exceeds K1's tolerance, the controller may also adjust the orientation, even when no translation is needed. The controller performs at most one correction per phase, without an additional VLM call.

The position criterion determines whether to correct the translation. As long as the episode remains active and no grasp alarm is pending, the executor advances to the next phase after the primary motion and any correction, even if a residual error remains.

\subsection{Reusable Language-Free Manipulation Skills}
\label{sec:skills}

We formulate grasping as grasp-point regression in a local coordinate frame and placement as ranking candidate poses given the geometry of the held object and its position relative to the gripper. The VLM specifies an object or destination by region ID. Both skill networks receive only visual and proprioceptive features and require no language input. We train them in randomized MuJoCo~\cite{mujoco} scenes generated independently of the downstream evaluation tasks. We use no LIBERO-PRO scenes, object assets, or trajectories for training. The weights of the VLM and skill networks remain fixed across downstream tasks. Appendix~\ref{app:skills} gives training and deployment parameters.

\subsubsection{Grasping from a Target Region}

\textbf{Grasp-point regression.} When the arm partially occludes the target and its identity can be reliably matched across frames, the system supplements the current geometry with a target point cloud recorded before approach. The horizontal coordinates of the local origin coincide with the center of the bounding rectangle of the object's upper contour. Its height is the 97.5th percentile of the point cloud heights. The gripper closes along the short axis of the rectangle. For nearly circular contours, the controller preserves the current orientation of the gripper's closing axis.

The network separately encodes the target and scene point clouds. It concatenates mean- and max-pooled features with wrist image features and a 14-dimensional vector describing object shape and gripper state to predict a normalized grasp point $\hat{x}$. Let $o$ be the local origin, $R(\theta)$ the planar rotation from the local to the world frame, and $r_x$ and $r_y$ the half-widths of the contour. The grasp point in world coordinates is
\begin{equation}
	\label{eq:point}
	\begin{aligned}
		p_{\xy} &= o_{\xy}+R(\theta)\diag(r_x,r_y)\hat{x}_{\xy},\\
		p_z &= o_z+0.025\,\hat{x}_z .
	\end{aligned}
\end{equation}
Lengths are in meters. The network predicts only the position. The executor selects the grasp side based on the surrounding space and approach direction.

\textbf{Supervision and execution.} During training, we randomize object shapes, scene layouts and initial gripper positions, with horizontal offsets ranging from 0 to \unit{22}{cm}. We retain examples in which a geometric expert lifts the object stably. We train the regressor on pre-grasp observations and expert grasp points using a smooth $L_1$ loss on normalized coordinates.

The controller uses the position of the finger-pad midpoint and the orientation of the gripper's closing axis to align and descend. It then closes the gripper and performs a test lift to \unit{66}{mm} above the grasp point. To determine whether the object moves with the gripper, the VLM combines visual evidence with measurements taken before closure, after closure, and after the test lift.

\subsubsection{Placement with Grasp Offsets}

\textbf{Inferring the gripper pose from the object target.} When the gripper holds a bowl by its rim, aligning the finger-pad midpoint with the center of the basket opening still leaves the bowl off-center. The placement skill must therefore account for the offset between the held object and the gripper when selecting a placement pose. Using the finger-pad poses before closure and at placement, the system transforms the pre-grasp and current object point clouds into the gripper frame, fuses matching surfaces and estimates the offset.

Let $c$ be the horizontal center of the target region, $b$ the horizontal offset of the object center from the finger-pad midpoint in the gripper frame, and $\delta_j$ the offset of a candidate placement location from $c$ in the world frame. For a given yaw angle $\psi_j$, the horizontal target for the finger-pad midpoint is
\begin{equation}
	\label{eq:placement}
	p_{j,\xy}=c+\delta_j-R(\psi_j)b .
\end{equation}

The candidate set includes the current gripper yaw, yaw offsets in \degval{15} increments up to \degval{90} in both directions, and four geometry-derived reference orientations. We sample placement offsets along the principal axes of the target region and estimate pre-contact heights from the object bottom, support surface, and region boundaries. Combining these choices yields 231 candidate poses.

\textbf{Pose scoring.} We project the held-object and target point clouds along 16 horizontal directions. We combine these projections with geometric margins, gripper opening, offsets, obstacle information and motion parameters to form a 44-dimensional feature vector. The network predicts a stable placement score $s_j$, a stricter score $q_j$ that also accounts for orientation and displacement requirements, and a motion cost $c_j$. The utility of a candidate is
\begin{equation}
	\label{eq:utility}
	v_j=s_j(0.8+0.2q_j)(1-0.32c_j).
\end{equation}

During training, we evaluate multiple candidate poses from the same initial grasp state. We label a placement as stable if the object is supported before release and rests stably within the target region after gripper retraction. A separate simulation of a seven-axis arm provides estimates of joint-limit risk, horizontal drift, and execution time for the motion cost. We jointly optimize a per-candidate prediction loss and a weighted pairwise ranking loss based on RankNet~\cite{ranknet}. We form pairs from the same initial grasp state to encourage the model to favor lower-cost poses when stability is similar.

\textbf{Candidate selection.} A candidate qualifies if the margins for the held object, gripper, and obstacles are each at least \unit{3}{mm}. If the reference pose selected by an auxiliary scorer qualifies, we limit the absolute yaw change to that of the reference pose. If no candidate qualifies, the fallback pose must require no more rotation than the reference pose and have no larger shortfall in any of the three margins. Among candidates with similar utility, we favor smaller rotations, shorter travel, and larger margins.

\subsection{Execution Evidence and Decision Handoffs}
\label{sec:handoff}

A test lift may leave the gripper empty, or a descending object may catch on the basket rim. After each skill, the VLM resumes control (a decision handoff) and checks the phase objective against current images and measurements.

\textbf{Probing for support.} The controller maintains the grasp while lifting, translating horizontally, and adjusting orientation as needed. It approaches the pre-contact pose from above and then probes downward over a short distance. If the gripper is near the estimated contact height and the measured descent is less than 25\% of the requested displacement on two consecutive probes, the controller applies a small preload once. The skill reports evidence of support only if the subsequent checks on height, horizontal position, and gripper opening all pass.

\textbf{Placement inside a container.} The executor performs an additional geometric check only when the target relation is \texttt{inside} and the support probe is inconclusive. It estimates the opening region $A$ and rim height $z_r$ from the upper portion of the container point cloud. Using the held-object point cloud and the current finger-pad pose, it computes the convex hull $B$ of the object's horizontal projection and estimates its bottom height $z_b$. We define horizontal containment and insertion depth as
\begin{equation}
	\label{eq:containment}
	R_{\xy}=\frac{|A\cap B|}{|B|},\qquad \Delta z=z_r-z_b .
\end{equation}

Here, $|\cdot|$ denotes area. If the opening estimate is reliable and both $R_{\xy}\geq 95\%$ and $\Delta z\geq \unit{3}{mm}$ hold, the skill reports partial entry into the container and leaves the release decision to the VLM. Bottom support remains unconfirmed. Otherwise, the VLM takes over fine-grained placement adjustments with standard tools. This geometric check requires no further downward motion.

\textbf{Confirmation and recovery.} As illustrated in \figref{fig:overview}, the placement skill returns control to the VLM with the gripper closed. Based on the latest observation and support evidence, the VLM decides whether to refine the placement pose or confirm the phase handoff from placement (phase 06) to release (phase 07). Opening the gripper requires a separate command.

If further actions remain, the VLM ends the current execution interval for fine-grained operations by submitting the current frame ID and phase handoff evidence. The simulator's native success criterion determines whether the episode succeeds.

\begin{table}[!ht]
	\centering
	\footnotesize
	\setlength{\tabcolsep}{2pt}
	\setlength{\abovecaptionskip}{4pt}
	\renewcommand{\arraystretch}{1.10}
	\caption{Zero-shot success and execution time on LIBERO-PRO. Each method runs 120 episodes. Times are in mm:ss.}
	\label{tab:main-time}
	\begin{tabular*}{\columnwidth}{@{\extracolsep{\fill}}lcccc@{}}
		\toprule
		Method & Successes & \shortstack{Success\\rate} & \shortstack{Mean time\\(all)} & \shortstack{Mean time\\(successes)} \\
		\midrule
		Robo-Harness K1 & 112/120 & 93.33\% & 10:55 & 9:01 \\
		\textbf{PhaseRUA} & 113/120 & 94.17\% & 7:41 & 6:22 \\
		\midrule
		Change & $+1$ & $+0.83$ pp & $-29.66\%$ & $-29.37\%$ \\
		\bottomrule
	\end{tabular*}
	\par\bigskip
	
	\caption{Zero-shot VLM inference on LIBERO-PRO. Only the last column excludes failed episodes.}
	\label{tab:main-inference}
	\begin{tabular*}{\columnwidth}{@{\extracolsep{\fill}}lcccc@{}}
		\toprule
		& & \multicolumn{3}{c}{Mean reasoning tokens} \\
		\cmidrule(l){3-5}
		Method & \shortstack{Calls per\\episode} & \shortstack{Per\\call} & \shortstack{Per\\episode} & \shortstack{Per successful\\episode} \\
		\midrule
		Robo-Harness K1 & 42.68 & 2,328 & 99,359 & 76,470 \\
		\textbf{PhaseRUA} & 36.13 & 1,216 & 43,946 & 36,604 \\
		\midrule
		Change & $-15.33\%$ & $-47.76\%$ & $-55.77\%$ & $-52.13\%$ \\
		\bottomrule
	\end{tabular*}
\end{table}
\section{Experiments}
\label{sec:experiments}
\subsection{Experimental setup}

\textbf{Benchmark and evaluation protocol.} We evaluate PhaseRUA on the Spatial, Object, and Goal suites of LIBERO-PRO~\cite{libero}. All agents use DeepSeek-V4.1-Flash-1214 with reasoning effort set to low. The default limits per episode are 1,200 control steps, 400 VLM calls, and one hour of wall-clock time. We count an episode as a failure if the agent stops or reaches any limit before the simulator signals success.

\textbf{Evaluation metrics.} We report the number of successful episodes and the success rate. Across all episodes, including failures, we measure mean wall-clock time, VLM calls per episode, reasoning tokens per call, and reasoning tokens per episode. We compute mean reasoning tokens per call by dividing the total number of reasoning tokens reported by the API by the total number of VLM calls across all evaluated episodes. All relative changes are computed from unrounded values. For successful episodes, we additionally report mean completion time and reasoning tokens per successful episode.

\subsection{Zero-Shot Evaluation on LIBERO-PRO}
\label{sec:zero-shot}

We ask whether PhaseRUA can reduce inference cost while maintaining task success without adapting to the benchmark. We compare PhaseRUA with Robo-Harness K1~\cite{k1} on 60 tasks and pair episodes by task and initial state (IDs 0 and 1). The evaluation is zero-shot for the entire PhaseRUA system. No component is trained or fine-tuned on LIBERO-PRO. Both skills retain the weights learned from independently generated synthetic scenes.

PhaseRUA completes 113 of 120 episodes and K1 completes 112 (Table~\ref{tab:main-time}). Of these, 108 are common successes. Only PhaseRUA succeeds in five episodes and only K1 in four. With similar observed success rates, PhaseRUA reduces mean wall-clock time by 29.66\%, from 10:55 to 7:41. Reasoning tokens per call fall more sharply than call frequency (Table~\ref{tab:main-inference}). PhaseRUA makes 15.33\% fewer calls per episode and uses 47.76\% fewer reasoning tokens per call. Together, these changes reduce mean reasoning tokens per episode by 55.77\%.


\subsection{Ablation Study}
\label{sec:ablation}

We evaluate five configurations on initial state 0 of each task (Tables~\ref{tab:ablation-time} and~\ref{tab:ablation-inference}). We reuse the 60 corresponding episodes for K1 and PhaseRUA. The other three configurations use the phase-aware framework with neither of the two learned skills (the phase-only agent), the grasp skill alone, or the placement skill alone. For placement alone, the agent caches object geometry at gripper closure during a standard K1 grasp.

\textbf{Phase-aware decision allocation.} The phase-only agent makes 6.87\% more calls than K1 but uses 46.95\% fewer reasoning tokens per call. Mean time falls by 9.68\%, from 12:50 to 11:35. Planning and checking phase handoff conditions still require VLM decisions. Explicit phase objectives and tool constraints can narrow the scope of each decision. After a test lift, for example, the VLM can focus on whether the object is secure without reconstructing task progress. This comparison captures the combined effect of phase constraints, prompts, and context.

\begin{table}[!ht]
	\centering
	\footnotesize
	\setlength{\tabcolsep}{2pt}
	\setlength{\abovecaptionskip}{4pt}
	\renewcommand{\arraystretch}{1.10}
	\caption{Ablation results on 60 LIBERO-PRO tasks with initial state 0. Times are in mm:ss.}
	\label{tab:ablation-time}
	\begin{tabular*}{\columnwidth}{@{\extracolsep{\fill}}lcccc@{}}
		\toprule
		Method & Successes & \shortstack{Success\\rate} & \shortstack{Mean time\\(all)} & \shortstack{Mean time\\(successes)} \\
		\midrule
		Robo-Harness K1 & 55/60 & 91.67\% & 12:50 & 9:50 \\
		Phases only & 54/60 & 90.00\% & 11:35 & 9:26 \\
		Phases + grasp & 57/60 & 95.00\% & 7:00 & 5:57 \\
		Phases + place & 56/60 & 93.33\% & 9:04 & 7:55 \\
		\textbf{PhaseRUA} (both) & 57/60 & 95.00\% & 7:20 & 6:28 \\
		\bottomrule
	\end{tabular*}
	\par\bigskip
	
	\caption{VLM inference for the five configurations in Table~\ref{tab:ablation-time}. Only the last column excludes failed episodes.}
	\label{tab:ablation-inference}
	\begin{tabular*}{\columnwidth}{@{\extracolsep{\fill}}lcccc@{}}
		\toprule
		& & \multicolumn{3}{c}{Mean reasoning tokens} \\
		\cmidrule(l){3-5}
		Method & \shortstack{Calls per\\episode} & \shortstack{Per\\call} & \shortstack{Per\\episode} & \shortstack{Per successful\\episode} \\
		\midrule
		Robo-Harness K1 & 46.55 & 2,753 & 128,161 & 87,764 \\
		Phases only & 49.75 & 1,461 & 72,662 & 60,991 \\
		Phases + grasp & 33.87 & 1,316 & 44,568 & 37,329 \\
		Phases + place & 42.43 & 1,384 & 58,725 & 48,100 \\
		\textbf{PhaseRUA} (both) & 34.37 & 1,211 & 41,605 & 36,514 \\
		\bottomrule
	\end{tabular*}
\end{table}

\textbf{Reusable language-free manipulation skills.} Compared with the phase-only agent, the grasp skill alone reduces calls per episode by 31.93\% and the placement skill alone by 14.71\%. A single invocation of the grasp skill covers alignment, closure, and the test lift. Enabling both skills reduces calls per episode by 30.92\% and reasoning tokens per call by 17.11\% relative to the phase-only agent.

\textbf{Inference cost and execution time.} The grasp-only agent and PhaseRUA each complete 57 of 60 episodes. Adding placement reduces reasoning tokens per episode from 44,568 to 41,605, the lowest of all configurations, but increases mean time from 7:00 to 7:20. Of the additional 20.4 seconds, 10.0 occur during API requests and 10.4 during the rest of execution.

\section{Conclusion}
We presented PhaseRUA, a phase-aware decision allocation framework that determines when the VLM should intervene and what it needs to reason about. By combining explicit phase objectives with learned, reusable language-free manipulation skills, PhaseRUA reduces both VLM invocation frequency and reasoning overhead per invocation. Without downstream task-specific training or fine-tuning, PhaseRUA maintains a high success rate on LIBERO-PRO while reducing reasoning tokens per episode by 55.77\% and mean execution time by 29.66\% compared with Robo-Harness K1. Future work will extend PhaseRUA to a broader range of manipulation skills and real-world robotic systems.



\appendices
\section{Skill Training and Execution Details}
\label{app:skills}
\setcounter{equation}{0}
\renewcommand{\theequation}{A\arabic{equation}}
\renewcommand{\theHequation}{app.\arabic{equation}}
\renewcommand{\thesubsection}{A.\arabic{subsection}}
\renewcommand{\thesubsectiondis}{\thesubsection}

\subsection{Grasp-Point Supervision}

For each of 128 procedurally generated object instances, we generate four layouts and sample one initial horizontal distance from each of four ranges per layout, for a total of 2,048 grasp attempts. The gripper must remain closed and the object must stay at least \unit{30}{mm} above its initial height throughout the final 10 control steps. Both fingers must make contact with the object in at least eight of these steps. After also checking the validity of target observations and the expert's execution status, we retain 2,024 training examples. The validation set contains 96 initial states with expert grasp-point annotations for 24 additional object instances.

The target and scene branches sample 256 and 384 points, respectively. Each branch uses a two-layer pointwise network with widths of 16 and 24 and produces a 48-dimensional feature vector after pooling. We downsample the wrist RGB image to $32\times32$ pixels and extract a 24-dimensional feature vector using two convolutional layers and global average pooling. Two hidden layers with widths of 96 and 64 map the concatenated 134-dimensional vector to three coordinates. We train with AdamW~\cite{adamw} for 60 epochs using an initial learning rate of 0.003, a batch size of 96 and a smooth $L_1$ loss with a transition point of 0.04. We select the checkpoint with the lowest mean Euclidean grasp-point error on the validation set.

\subsection{Placement Labels and Ranking Loss}

For each of 3,058 valid initial grasp states, we sample 12 of 231 candidates, including poses at the current orientation and at offsets of $\pm15^{\circ}$. We restore the same initial grasp state before each trial, yielding 36,696 training records. We use 383 separate initial states for validation. A four-degree-of-freedom gripper performs placement, release and retraction in MuJoCo. A stable placement requires support before release and a stable object within the target after retraction. The strict label additionally requires a pre-release tilt of at most \degval{10} and horizontal displacement of at most \unit{5}{mm} from the pre-release position both at the end of release and after retraction.

To estimate motion costs, we run 7,488 simulations of a seven-axis arm carrying off-center loads in a separate MuJoCo environment. We use Panda arm and gripper dynamics from robosuite~\cite{robosuite}. We estimate joint-limit risk, horizontal drift and duration by trilinear interpolation over rotation angle, horizontal travel and descent distance. We normalize rotation angle, joint-limit risk, drift, duration, control step count and horizontal displacement after release, then sum them with respective weights of 0.22, 0.27, 0.18, 0.13, 0.14 and 0.06. We use simulated contacts and ground-truth object poses only for supervision and offline evaluation.

The main scoring network has three hidden layers of widths 128, 128 and 64 with SiLU activations. For its three outputs, we compute binary cross-entropy losses against the stable label, the strict label and the soft cost label, respectively. We weight the losses by 1, 0.75 and 0.8 and average their weighted sum to obtain $L_{\mathrm{pt}}$. Substituting the labels into~\eqref{eq:utility} gives the target utility $v_j^{\ast}$. For candidates from the same initial state, we assign a weight $w_{ij}$ to each ordered pair with utility difference $d_{ij}=v_i^{\ast}-v_j^{\ast}$ greater than 0.015. The training objective is
\begin{equation}
\label{eq:place-loss}
\begin{aligned}
L_{\mathrm{place}} &= L_{\mathrm{pt}}\\
 &\quad +0.32\,\frac{\sum_{i,j}w_{ij}\,\softplus\!\bigl(-8(v_i-v_j)\bigr)}
                     {\max\!\bigl(1,\sum_{i,j}w_{ij}\bigr)},\\
w_{ij} &= 0.25+d_{ij}.
\end{aligned}
\end{equation}
We sum over these pairs only. We train with AdamW for 60 epochs (initial learning rate 0.0025, batch size 128 initial states) and validate every five epochs. For each seed, we test the selected model on 269 independent synthetic scenes, running full pose selection and simulated release. We compare strict success and stable placement counts first, followed by the number of large wrist rotations and mean rotation angle.

\subsection{Candidate Filtering and Control Parameters at Deployment}

\textbf{Reference pose and candidate set.} The auxiliary scorer takes a 41-dimensional vector of geometric and state features. We train it on 3,180 independent synthetic initial states, testing eight candidates per state and using both placement quality and pairwise preferences as supervision. At deployment, we construct 45 base candidates from four geometric reference orientations and the current orientation. We select the reference pose from this set. If none passes the margin checks, we use the candidate with the highest auxiliary score among the original 36 geometric reference candidates. The main scorer independently evaluates all 231 candidates. We keep the two sets of scores separate.

If every candidate has a minimum margin below \unit{3}{mm}, we set the lower bound for each margin to the smaller of the corresponding reference margin and \unit{3}{mm}. An alternative pose must require no more rotation than the reference and have at least one positive margin. We give priority to candidates with all margins nonnegative, then retain those whose minimum margin is within \unit{1}{mm} of the best minimum margin in the set. If no alternative qualifies, we retain the reference pose. These margin checks use estimates from visible surfaces, so they cannot guarantee that the full trajectory is free of collisions.

\textbf{Execution cost for near-optimal candidates.} Let $\alpha_j$ denote the absolute rotation angle in radians, $l_j$ the horizontal travel and $\mu_j$ the smallest of the three margins. We measure lengths in meters. As the reference rotation angle increases from \degval{60} to \degval{120}, the maximum allowed gap between a candidate's utility and the best utility in the eligible set increases linearly from 0.08 to 0.25. Outside this interval, we use the corresponding endpoint value. Let $C$ clip its argument to $[0,1]$. Among candidates within the allowed gap, we select the one that maximizes
\begin{equation}
\label{eq:deployment}
\begin{aligned}
J_j &= v_j-0.32\left(\frac{\alpha_j}{\pi}\right)^{1.25}
          -0.018C\left(\frac{l_j}{0.15}\right)\\
    &\quad +0.012C\left(\frac{\mu_j-0.003}{0.012}\right).
\end{aligned}
\end{equation}

\textbf{Action budgets.} Coarse motions use K1's target tracking and stall detection. The primary motion can take up to 120 control steps, with a K1 position tolerance of \unit{3}{mm}. The phase-level position check uses a default tolerance of \unit{20}{mm}, which can be relaxed to at most \unit{50}{mm}, and can cover the most recent 1 to 12 frames. A residual correction takes at most 12 steps and can adjust orientation by at most \degval{15}. Grasp control and placement pre-positioning each allow up to 100 updates. The total budgets for a single grasp or placement skill invocation are 220 and 240 control steps, respectively.

\textbf{Skill applicability.} The grasp skill is preferred for free objects accessible from above. If no valid region is available, the VLM can continue querying. After three consecutive region queries without a valid current region, the executor enables standard tools for fine-grained grasping. Placement requires evidence that the gripper holds an object. The agent uses standard tools for adjacency or alignment goals, or when the preceding transport constrains only one axis. The VLM may also report that the skill is unsuitable for lateral insertion or when the destination is out of view. If a skill stops after moving, execution resumes from the current state. For certain placement errors before the first control step, the agent may retry once after updating its observations.

\textbf{Near-contact detection.} Placement pre-positioning requires horizontal and vertical errors of at most \unit{3}{mm} each and a yaw error of at most \unit{0.028}{rad}. The first probe requests a \unit{3}{mm} descent. After a low response, the requested descent decreases to \unit{0.6}{mm}. After two consecutive low responses, the finger-pad height must lie between \unit{-6}{mm} and \unit{+12}{mm} relative to the estimated contact height. After applying a light preload, the controller checks that the height change is within \unit{1.2}{mm} and checks the gripper opening and horizontal position.

\textbf{Opening estimation.} We set the lower bound of the upper point band to \unit{6}{mm} below the 98th percentile of the target point cloud heights. We project this band onto a horizontal grid with \unit{1}{mm} resolution and extract the central connected region enclosed by the contour. If partial occlusion breaks the contour, we allow one attempt to complete the horizontal outline using previously observed points in the occluded region that pass a depth consistency check. The rim height remains the median height of the current band. We estimate the height of the bottom of the held object by adding the 0.8th percentile of its local point heights to the current finger-pad height.

\end{document}